\documentclass{article}

\usepackage{PRIMEarxiv}

\usepackage[utf8]{inputenc} 
\usepackage[T1]{fontenc}    
\usepackage{hyperref}       
\usepackage{url}            

\usepackage{amsmath}
\usepackage{amsfonts}
\usepackage{amssymb}

\usepackage{booktabs}
\usepackage{multirow,array}
\usepackage[table]{xcolor}
\usepackage{tabularx}
\usepackage{threeparttable}
\usepackage{makecell}
\usepackage{enumitem}
\usepackage{placeins}

\usepackage{algorithm}
\usepackage{algpseudocode}

\usepackage[authoryear,longnamesfirst]{natbib}

\usepackage{nicefrac}       
\usepackage{microtype}      
\usepackage{fancyhdr}       
\usepackage{graphicx}       
\graphicspath{{figures/}{media/}} 

\title{CoVer: Collaborative Verification with Structured Editing for Aspect Sentiment Triplet Extraction
}

\author{
  Wenna Lai\\
  The Hong Kong Polytechnic University\\
  Hong Kong, Hong Kong SAR\\
  \texttt{winnelai05@gmail.com} \\
   \And
    Haoran Xie\thanks{Corresponding author.} \\
  Lingnan University \\
  Hong Kong, Hong Kong SAR\\
  \texttt{hrxie@ln.edu.hk} \\
  \And
  Qing Li \\
  The Hong Kong Polytechnic University \\
  Hong Kong, Hong Kong SAR\\
  \texttt{qing-prof.li@polyu.edu.hk} \\
  \And
  S. Joe Qin \\
  Lingnan University \\
  Hong Kong, Hong Kong SAR\\
  \texttt{joeqin@ln.edu.hk} \\
}

\begin{document}
\maketitle

\begin{abstract}
Aspect Sentiment Triplet Extraction (ASTE) aims to extract structured triplets comprising aspect terms, opinion terms, and sentiment polarities. Existing ASTE methods often treat each predicted triplet as an indivisible candidate to be accepted, rejected, or reranked. However, prediction errors often exhibit partial correctness, where a flawed candidate may contain correct elements while failing as a complete triplet. Such candidate-level decisions can filter unsupported predictions, but they provide limited guidance for localizing errors in flawed candidates or assessing their potential for further refinement. To address this granularity mismatch, we propose CoVer, a collaborative verification framework with structured editing for ASTE refinement. CoVer coordinates a diagnostic verifier with a multi-role generator. The verifier predicts triplet-level support and element-level statuses for generated candidates, and a rule-based router maps these diagnostic signals to structured edit actions. To train this collaborative refinement process, we construct controlled synthetic errors from gold triplets and further augment them with model-generated errors, aligning diagnostic supervision with generator refinement. During inference, CoVer verifies and refines the candidate set until it stabilizes. Experiments across four ASTE benchmarks and five random seeds show that CoVer outperforms prior representative baselines, achieving 71.31 average F1. Further analysis reveals that CoVer reduces major structured errors and improves extraction completeness while maintaining precision.
\end{abstract}


\section{Introduction}

Aspect Sentiment Triplet Extraction (ASTE) predicts structured triplets consisting of an aspect term, an opinion term, and their sentiment polarity~\citep{Peng_Xu_Bing_Huang_Lu_Si_2020, naglik-lango-2024-aste}. By linking sentiment polarities to the corresponding aspect terms and opinion terms, ASTE turns subjective text into structured sentiment evidence for opinion mining, review summarization, recommendation, and product analysis \citep{Cui_Wang_Ho_Cambria_2023,lai2025llmsteamup}. This structured formulation also makes ASTE more demanding than coarse sentiment classification, since a model needs to identify not only the expressed sentiment, but also the textual elements and relations that support it.

Recent ASTE studies have explored a wide range of extraction paradigms, including tagging-based models \citep{xu-etal-2020-position}, MRC-based methods \citep{Dual-MRC21, zhai-etal-2022-com}, span-based frameworks \citep{xu-etal-2021-learning, zhao-etal-2024-dual}, table-filling methods \citep{SIMSTAR, sun-etal-2024-minicongts}, and generative methods \citep{acl/Zhang0DBL20, coling/GaoFLLLLBY22}.
Although these approaches differ in formulation, their outputs are often handled through candidate-level decisions, such as decomposed extraction \citep{EPMEI, DGSEP}, decoding probabilities, or heuristic filtering \citep{acl/MVP, bodke-etal-2025-pastel}. This treatment is effective when a candidate is fully correct or entirely unsupported. However, ASTE predictions frequently fall between these two cases. They may predict partially correct sentiment elements or preserve a plausible sentiment relationship while containing localized errors. A binary accept-or-reject decision cannot distinguish such recoverable candidates from fundamentally unsupported ones. Therefore, rejecting the entire candidate may discard useful structured information, while accepting it propagates the remaining errors.

\begin{figure*}
\centering
\includegraphics[width=0.92\linewidth]{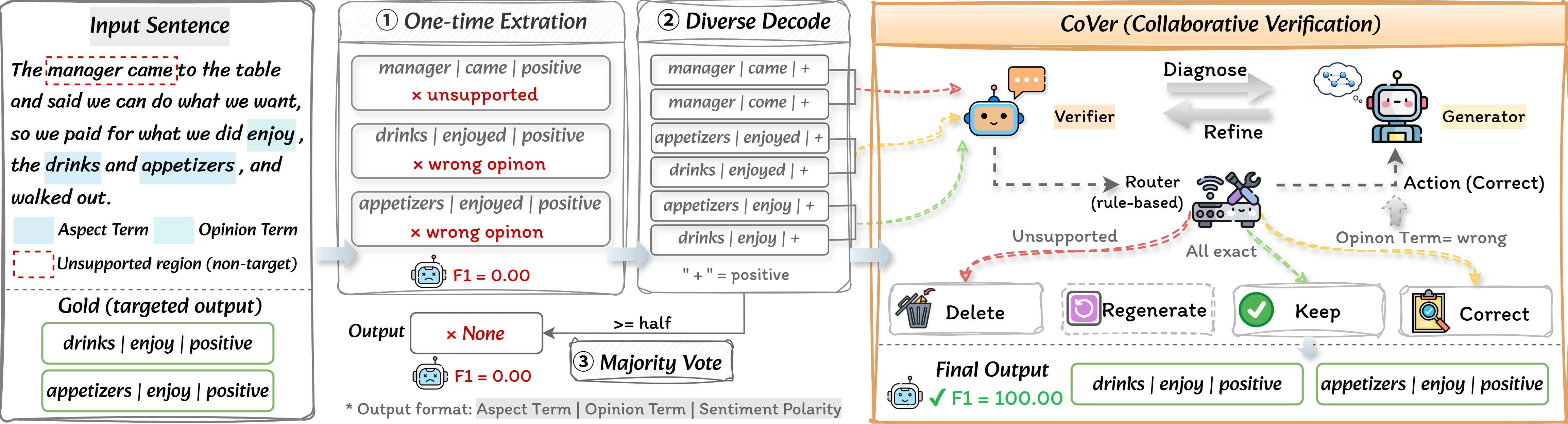}
\caption{An example comparing CoVer with one-time extraction, diverse decoding, and majority voting. Predicted ASTE candidates may contain unsupported triplets or localized element errors. CoVer diagnoses each candidate and routes it to an edit action for generator refinement, improving extraction completeness while maintaining precision.}
\label{fig:example}
\end{figure*}

This granularity mismatch becomes clearer when different strategies are applied to the same sentence, as shown in Figure~\ref{fig:example}. A one-time extraction pass produces \textit{(manager, came, positive)}, which is not targeted by the sentence, together with \textit{(drinks, enjoyed, positive)} and \textit{(appetizers, enjoyed, positive)}, whose aspect terms and sentiment polarities are correct but whose opinion terms are inexact. Diverse decoding introduces more alternatives, but it also mixes exact triplets with non-target or partially invalid ones. Majority voting further favors frequent candidates, which may still be inexact when the exact triplets are not dominant.
These outcomes suggest that candidates do not merely differ in overall quality but often call for different edit decisions, since some triplets can be kept, some can be deleted, and others can be refined once the erroneous element is localized.  
This motivates treating imperfect ASTE predictions as editable intermediate structures that can be verified and refined, rather than as final outputs to be simply selected or discarded.

Following this view, we propose \textbf{CoVer}, a \textbf{Co}llaborative \textbf{Ver}ification framework with structured editing for ASTE. CoVer coordinates a multi-role generator with a diagnostic verifier. 
The generator extracts candidate triplets from the input sentence, and the verifier evaluates each candidate by predicting its triplet-level support and element-level statuses. A rule-based router maps these diagnostic signals to an edit action for the generator. Guided by this action and the element-level statuses, the generator performs targeted refinement when localized errors are detected.
Through this process, verification is converted from a passive reliability signal into executable feedback for structured editing.
This design reflects a task-driven division of labor between discriminative verification and generative refinement. The verifier focuses on diagnosing candidate errors, while the generator uses this feedback to refine sentence-grounded triplets.
This division further parallels the emerging paradigm of large language model (LLM)-based collaboration in affective computing~\citep{lai2025llmsteamup}, in which task-specific modules are integrated with generative models for related tasks. Conceptually, the collaborative architecture offers a computational analogy to \textit{Dual Process Theory}~\citep{dualprocess} accounts of cognition that distinguish fast, task-specific judgment from slower, deliberative reasoning.

To support this collaboration during training, CoVer trains the verifier and generator on aligned error patterns. We first derive diagnostic labels and edit targets from the same gold triplets by constructing controlled synthetic errors over triplet elements. During training, we further augment the candidate pool with model-generated errors, exposing the verifier and generator to mistakes that arise during collaborative refinement. This alignment enables the verifier to produce diagnostic signals that are directly usable by the generator during triplet editing. Experiments on four ASTE benchmarks show that CoVer consistently improves the generative extractor over one-time extraction and candidate-level selection baselines. Further analysis shows that CoVer significantly reduces detected structured errors and improves extraction completeness without sacrificing precision. 


Our contributions are summarized as follows.
\begin{itemize}
    \item We identify a granularity mismatch between candidate-level decisions and element-level recoverable errors in ASTE, and propose \textbf{CoVer}, a collaborative framework that converts diagnostic verification into structured edit actions.
    \item We introduce an aligned collaborative training strategy that derives verifier diagnostics and generator edit targets from the same matched gold triplets and progressively adapts both modules to model-generated errors.
    \item Experiments on four ASTE benchmarks show consistent gains over end-to-end extraction and candidate-level selection baselines, with detailed analyses confirming reductions in major structured errors.
\end{itemize}

\section{Related Work}
\label{sec:relatedwork}
\subsection{Aspect Sentiment Triplet Extraction}


Aspect Sentiment Triplet Extraction (ASTE) aims to extract aspect terms, opinion terms, and the sentiment polarities expressed toward the aspects as structured triplets~\citep{tkde/SchoutenF16, zhang-etal-2024-sentiment}.
Compared with subtasks such as aspect term extraction, opinion term extraction, or aspect-level sentiment classification, ASTE requires not only correct sentiment elements but also correct relationships among them \citep{lai2025E4L, bodke-etal-2025-pastel}. Existing studies have improved end-to-end ASTE from different modeling perspectives, including span-based extraction \citep{xu-etal-2021-learning, zhao-etal-2024-dual}, sequence labeling and tagging schemes~\citep{Peng_Xu_Bing_Huang_Lu_Si_2020, xianlong-etal-2023-tagging}, graph-based modeling~\citep{chen-etal-2022-enhanced}, grid tagging~\citep{sun-etal-2024-minicongts}, and table filling~\citep{zhang-etal-2022-boundary, SIMSTAR}. Another line of work formulates ASTE as machine reading comprehension (MRC), decomposing extraction into query-based prediction steps~\citep{Dual-MRC21, zhai-etal-2022-com, Zou2024AMS}.
More recently, generative methods have become popular with the rise of Large Language Models (LLMs), where language models directly produce structured triplets in a natural language sequence \citep{acl/Zhang0DBL20, emnlp/ZhangD0YBL21, acl/MVP}. 
Although these methods improve extraction accuracy, they mainly focus on designing stronger extractors or generators, while fine-grained errors in generated triplets are not explicitly diagnosed or leveraged to guide subsequent correction.

\subsection{LLM-based Collaboration and Verification}
Recent work has increasingly used LLMs or auxiliary modules to collaboratively verify, rerank, or revise generated outputs, motivated by the need to mitigate
hallucination and improve output faithfulness in generative systems~\citep{Li2024ASO, lai2025llmsteamup}. 
For structured prediction, verification is particularly important because
an output may be well-formed while only some of its components are
faithful to the input \citep{SimRP, rvisa}. Existing verification signals are commonly leveraged as confidence scores \citep{xu-etal-2024-sayself, lai2024mtisa}, reranking criteria~\citep{self-scorer}, or candidate-level filtering decisions \citep{Zhang2025100DA}. In ASTE, PASTEL \citep{bodke-etal-2025-pastel} adopts an LLM-as-a-judge strategy to evaluate candidate triplets after decomposed extraction. However, such candidate-level judging still treats a triplet as an indivisible unit.
It can identify whether a candidate should be preferred, but it does not
explicitly localize which element is wrong or whether the candidate is
recoverable. In contrast, CoVer collaborates with a task-specific diagnostic verifier that predicts both triplet-level support and element-level statuses and converts these fine-grained signals into edit actions for generator refinement.

\section{Methodology}
\label{sec:methodology}

\begin{figure*}
\centering
\includegraphics[width=0.95\linewidth]{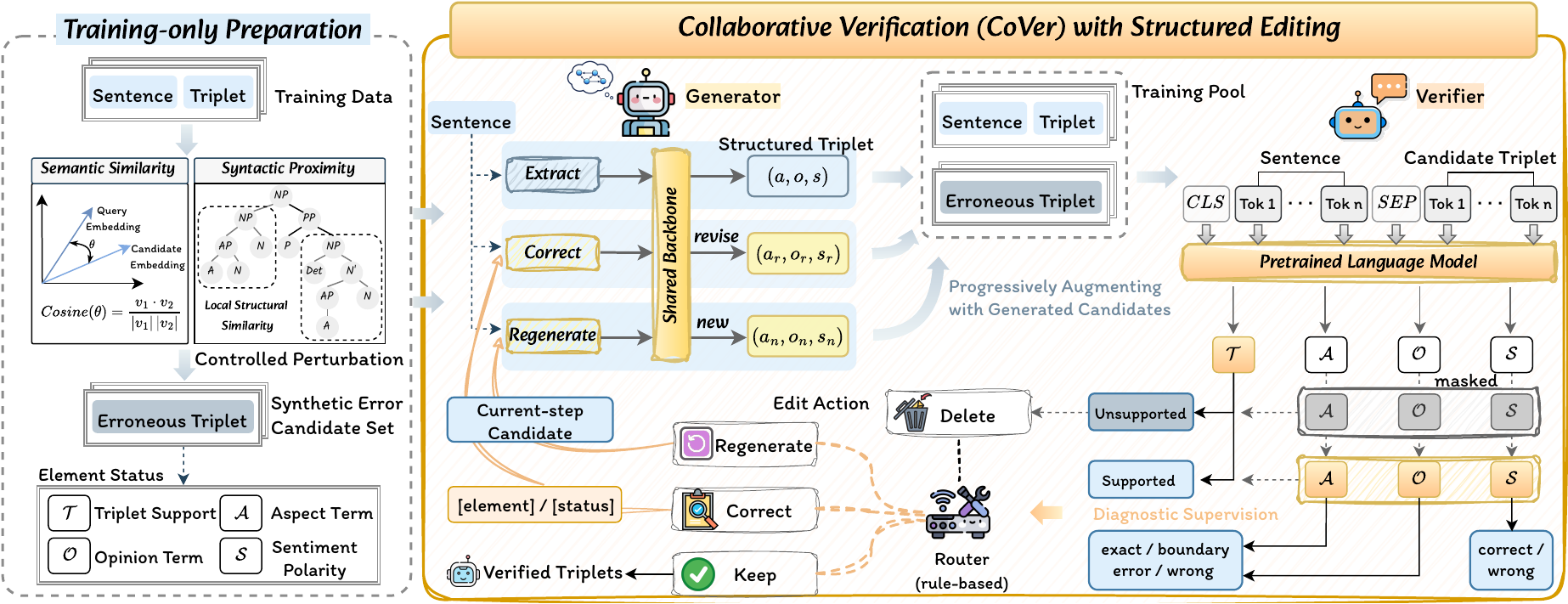}
\caption{An overview of CoVer. Left: training-only preparation is performed offline to construct initial synthetic erroneous candidates from gold triplets. Center: the shared generator performs extraction, correction, and regeneration. Right: for each candidate triplet $(a, o, s)$, the verifier predicts triplet-level support $\mathcal{T}$ and element-level statuses including $\mathcal{A}, \mathcal{O}, \mathcal{S}$. The rule-based router converts them into an edit action that determines the generator's next operation.
}
\label{fig:framework}
\end{figure*}

\subsection{Task Formulation}

Given a sentence \(x\), ASTE aims to predict a set of sentiment triplets
\(\mathcal{Y}=\{(a,o,s)\}\), where \(a\) is an aspect term, \(o\) is an opinion term, and \(s\in\{\textit{positive},\textit{negative},\textit{neutral}\}\) is the
sentiment polarity.

\subsection{Overview of CoVer}
As illustrated in Figure~\ref{fig:framework}, CoVer consists of a shared generator \(G\), a diagnostic verifier \(V\), and a deterministic router \(R\). The generator first extracts a candidate set from the input sentence. For each candidate \(c_t\) at verification step \(t\), the verifier predicts diagnostic signals \(z_t=V(x,c_t)\), and the router maps them to an edit action \(e_t=R(z_t)\). The candidate is then accepted, deleted, or returned to the generator for correction or regeneration.  
This decomposition separates triplet-level support from element-level correctness, enabling unsupported candidates to be filtered and partially correct ones to be revised.

\subsection{Synthetic Error Candidate Construction}
\label{sec:synthetic-candidate-construction}

We construct synthetic erroneous candidates for the initial training stage by perturbing each gold triplet separately. For a gold triplet \(y=(a,o,s)\), we retrieve syntactically proximate aspect term and opinion term replacements from the sentence and rank them by semantic similarity to the original element. We keep only the top \(K\) candidates from each perturbation source to maintain diversity without over-expanding the negative set. Single-triplet sentences are skipped for negative construction, while their gold triplets are still kept as positive verification instances. This is because such sentences offer limited plausible replacements, and excluding them helps preserve the balance of the verification corpus.

The controlled perturbations are grouped into single-element changes and compound changes. Single-element changes modify exactly one component, including aspect term replacement, opinion term replacement, boundary variation, or sentiment polarity flipping. Compound changes combine two or more such modifications, and may also include cross-triplet combinations when multiple gold triplets occur in the same sentence. After deduplication and removal of candidates that match any gold triplet, we randomly retain at most \(K\) negatives for each gold triplet. The retained candidates are then labeled by the same gold-matching procedure used in the main method.

\begin{algorithm}[h]
\caption{Synthetic Error Candidate Construction}
\label{alg:synthetic-candidate-construction}
\begin{algorithmic}[1]
\Require Sentence \(x\), gold triplets \(\mathcal{Y}\), sentiment polarity label set \(\mathcal{S}\), Syntactic retriever \(\operatorname{Syn}(\cdot)\), semantic similarity scorer \(\operatorname{sim}(\cdot,\cdot)\), error candidate budget \(K\)
\Ensure Synthetic negative candidate set \(\hat{\mathcal{Y}}^{-}\)

\State \(\hat{\mathcal{Y}}^{-}\leftarrow \emptyset\)

\ForAll{\(y=(a,o,s)\in\mathcal{Y}\)}
    \State \(\mathcal{A}_y \leftarrow \operatorname{TopK}(\operatorname{Syn}(x,a), K;\operatorname{sim}(\cdot,a))\)
    \State \(\mathcal{O}_y \leftarrow \operatorname{TopK}(\operatorname{Syn}(x,o), K;\operatorname{sim}(\cdot,o))\)
    \State \(\mathcal{B}_y \leftarrow \operatorname{TopK}(\operatorname{Boundary}(a,o), K)\)
    \State \(\mathcal{P}_y \leftarrow \{(a,o,\hat{s})\mid \hat{s}\in\mathcal{S}\setminus\{s\}\}\)

    \State \(\mathcal{C}_{a} \leftarrow \{(\hat{a},o,s)\mid \hat{a}\in\mathcal{A}_y\}\)
    \State \(\mathcal{C}_{o} \leftarrow \{(a,\hat{o},s)\mid \hat{o}\in\mathcal{O}_y\}\)
    \State \(\mathcal{C}_{\mathrm{single}} \leftarrow \mathcal{C}_{a}\cup\mathcal{C}_{o}\cup\mathcal{B}_y\cup\mathcal{P}_y\)

    \State \(\mathcal{C}_{\mathrm{comp}} \leftarrow
    \operatorname{Combine}_{\geq 2} (\mathcal{A}_y,\mathcal{O}_y,\mathcal{B}_y,\mathcal{P}_y)\)
    \State \(\mathcal{C}_{\mathrm{comp}} \leftarrow
    \operatorname{Sample}(\mathcal{C}_{\mathrm{comp}}, \min(K,|\mathcal{C}_{\mathrm{comp}}|))\)

    \State \(\mathcal{C}_{\mathrm{cross}} \leftarrow \emptyset\)
    \ForAll{\(y_j=(a_j,o_j,s_j)\in\mathcal{Y}\setminus\{y\}\)}
        \State \(\mathcal{C}_{\mathrm{cross}} \leftarrow
        \mathcal{C}_{\mathrm{cross}}\cup\{(a,o_j,s),(a_j,o,s)\}\)
    \EndFor
    \State \(\mathcal{C}_{\mathrm{cross}} \leftarrow
    \operatorname{Sample}(\mathcal{C}_{\mathrm{cross}}, \min(K,|\mathcal{C}_{\mathrm{cross}}|))\)

    \State \(\mathcal{C}_y \leftarrow
    \mathcal{C}_{\mathrm{single}}\cup
    \mathcal{C}_{\mathrm{comp}}\cup
    \mathcal{C}_{\mathrm{cross}}\)

    \State Remove duplicates and candidates in \(\mathcal{Y}\) from \(\mathcal{C}_y\)
    \State \(\mathcal{C}_y \leftarrow \operatorname{Sample}(\mathcal{C}_y,\min(K,|\mathcal{C}_y|))\)
    \State \(\hat{\mathcal{Y}}^{-}\leftarrow \hat{\mathcal{Y}}^{-}\cup \mathcal{C}_y\)
\EndFor

\State \Return \(\operatorname{Dedup}(\hat{\mathcal{Y}}^{-})\)
\end{algorithmic}
\end{algorithm}

\subsection{Verifier with Fine-grained Diagnostics}
\label{sec:verification}

Rather than making a binary correct-or-incorrect decision, the verifier
provides factorized diagnostic feedback. 

Given a sentence \(x\) and a candidate
triplet \(c=(a,o,s)\), it predicts
\(
    V(x,c)=(\mathcal{T},\mathcal{A},\mathcal{O},\mathcal{S}),
\)
where \(\mathcal{T}\) denotes triplet-level support, \(\mathcal{A}\) and \(\mathcal{O}\) denote the
aspect and opinion statuses, and \(\mathcal{S}\) denotes the sentiment polarity status.

The triplet support label \(\mathcal{T}\in\{\textit{supported},\textit{unsupported}\}\) does not indicate that all elements are correct. 
Instead, it indicates whether the candidate can be reliably matched to a gold
triplet for element-level diagnosis.
For a supported candidate,
\(\mathcal{A},\mathcal{O}\in\{\textit{exact},\textit{boundary\_error},\textit{wrong}\}\) and
\(\mathcal{S}\in\{\textit{correct},\textit{wrong}\}\).
A \textit{boundary\_error} denotes a non-exact boundary variant of the matched gold element, while \textit{wrong} denotes a replacement or non-overlapping mismatch.


During training, we derive diagnostic labels by deterministically matching each
candidate with the gold triplet set. For a candidate \(c\) and a gold triplet
\(y\in\mathcal{Y}\), the matching cost \(d(c,y)\) is defined as the number of
wrong elements among the aspect term, opinion term, and sentiment polarity. The matched gold triplet \(y^\dagger\) is then selected as
\begin{equation}
y^\dagger=\arg\min_{y\in\mathcal{Y}} d(c,y).
\label{eq:gold_alignment}
\end{equation}
Boundary errors are not counted in \(d(c,y)\), since they may still indicate
the same aspect or opinion mention, but are labeled later as element-level statuses. If several gold triplets have the same cost, we break ties by the lexical overlap between the candidate and gold spans. A candidate is labeled unsupported when \(d(c,y^\dagger)\geq 2\). Otherwise, it is supported, and its
element-level statuses are assigned with respect to \(y^\dagger\).


\subsection{Routing Diagnostic Signals to Edit Actions}
\label{sec:routing}

The router deterministically converts verifier outputs into edit actions and
introduces no trainable parameters.
For a supported candidate, it counts the number of diagnosed element-level
problems:
\begin{equation}
m=
\mathbb{I}[\mathcal{A}\neq\textit{exact}]
+
\mathbb{I}[\mathcal{O}\neq\textit{exact}]
+
\mathbb{I}[\mathcal{S}=\textit{wrong}].
\end{equation}
Both boundary errors and wrong elements contribute to \(m\) because both require revision. 
Then, the router is defined as
\begin{equation}
R(z)=
\begin{cases}
\textsc{Delete},
    & \mathcal{T}=\textit{unsupported},\\
\textsc{Keep},
    & \mathcal{T}=\textit{supported},\ m=0,\\
\textsc{Correct}(q,f_q),
    & \mathcal{T}=\textit{supported},\ m=1,\\
\textsc{Regenerate},
    & \mathcal{T}=\textit{supported},\ m\geq 2,
\end{cases}
\label{eq:routing}
\end{equation}
where \(q\) is the unique element diagnosed as the edit target when \(m=1\), and \(f_q\) indicates its diagnostic status. 
Accordingly, CoVer applies targeted correction only to a single localized error. When multiple issues are diagnosed, sequential correction would implicitly impose an editing order and may allow errors to propagate across steps. To avoid this, the router invokes \textsc{Regenerate} as a bounded fallback that rewrites the whole triplet in one step rather than enforcing an arbitrary sequence of local edits.




\subsection{Generator for Extraction and Structured Editing}
\label{sec:generator}

The generator is a shared sequence-to-sequence model whose role is specified through the instruction prompt. It serves as both an initial extractor and a structured editor, with the specific operation selected by the router based on the verifier diagnosis:
\begin{equation}
\begin{aligned}
G_{\mathrm{ext}}(x)
    &\rightarrow c,\\
G_{\mathrm{cor}}(x,c,q,f_q)
    &\rightarrow c',\\
G_{\mathrm{reg}}(x,c)
    &\rightarrow c'.
\end{aligned}  
\end{equation}
Extraction produces initial triplets with \(G_{\mathrm{ext}}\), correction revises the diagnosed problematic element \(q\) according to its status \(f_q\) with \(G_{\mathrm{cor}}\), and regeneration rewrites the candidate with \(G_{\mathrm{reg}}\) when multiple issues are diagnosed. All three roles share the same model parameters.

\subsection{Training}
\label{sec:training}

CoVer is trained in two stages, as summarized in
Algorithm~\ref{alg:cover_training}. The initial stage bootstraps the generator and the verifier from gold triplets and a synthetic candidate set. The collaborative stage then lets the two modules learn from the current behavior of each other. 
\begin{algorithm}[ht]
\caption{CoVer Training}
\label{alg:cover_training}
\begin{algorithmic}[1]
\Require Training set
\(\mathcal{D}_{\mathrm{tr}}=\{(x_i,\mathcal{Y}_i)\}\);
synthetic candidate set \(\mathcal{P}\);
router \(R\);
maximum training rounds \(M\);
replay parameters \(\rho_0,\gamma\)

\Statex \textbf{Stage I: Initial Training}
\State Construct
\(\mathcal{D}_{\mathrm{ext}}^0\),
\(\mathcal{D}_V^0\), and
\(\mathcal{D}_{\mathrm{edit}}^0
=
\mathcal{D}_{\mathrm{cor}}^0
\cup
\mathcal{D}_{\mathrm{reg}}^0\)
\State
\(V_0\gets
\Call{TrainVerifier}{\mathcal{D}_V^0}\)
\State
\(G_0\gets
\Call{TrainGenerator}{
\mathcal{D}_{\mathrm{ext}}^0
\cup
\mathcal{D}_{\mathrm{edit}}^0}\)

\Statex \textbf{Stage II: Collaborative Training}
\For{\(r=0,\ldots,M-1\)}
    \State
    \(\mathcal{D}_{V,\mathrm{gen}}^r\gets\varnothing\),
    \(\mathcal{D}_{\mathrm{edit,gen}}^r\gets\varnothing\)
    \ForAll{\((x,\mathcal{Y})\in\mathcal{D}_{\mathrm{tr}}\)}
        \State
        \(\mathcal{C}_r(x)\gets
        G_r.\Call{Decode}{x}\)
        \ForAll{\(c\in\mathcal{C}_r(x)\)}
            \State
            \((z^\ast,y^\dagger)\gets
            \Call{Matching}{x,c,\mathcal{Y}}\)
            \State
            \(\mathcal{D}_{V,\mathrm{gen}}^r
            \gets
            \mathcal{D}_{V,\mathrm{gen}}^r
            \cup
            \{(x,c,z^\ast)\}\)
            \State
            \(\hat e_r\gets R(V_r(x,c))\)
            \If{\(\hat e_r\in
            \{\textsc{Correct},\textsc{Regenerate}\}\)}
                \State
                \(\mathcal{D}_{\mathrm{edit,gen}}^r
                \gets
                \mathcal{D}_{\mathrm{edit,gen}}^r
                \cup
                \{(p_{\hat e_r}(x,c),y^\dagger)\}\)
            \EndIf
        \EndFor
    \EndFor
    \State
    \(\rho_r\gets\min(1,\rho_0\gamma^r)\)
    \State
    \(\widetilde{\mathcal{D}}_V^r\gets
    \mathcal{D}_{V,\mathrm{gen}}^r
    \cup
    \operatorname{Sample}(\mathcal{D}_V^0,\rho_r)\)
    \State
    \(\widetilde{\mathcal{D}}_G^r\gets
    \mathcal{D}_{\mathrm{ext}}^0
    \cup
    \mathcal{D}_{\mathrm{edit,gen}}^r
    \cup
    \operatorname{Sample}(\mathcal{D}_{\mathrm{edit}}^0,\rho_r)\)
    \State
    \(V_{r+1}\gets
    \Call{UpdateVerifier}{
    V_r,\widetilde{\mathcal{D}}_V^r}\)
    \State
    \(G_{r+1}\gets
    \Call{UpdateGenerator}{
    G_r,\widetilde{\mathcal{D}}_G^r}\)
\EndFor
\State \Return \(G_M,V_M\)
\end{algorithmic}
\end{algorithm}

\subsubsection{Initial Training}
Initial training results in models \(G_0\) and \(V_0\) that provide a cold start for the generator and verifier before their interaction is enabled. We first construct a synthetic candidate set containing erroneous candidates generated by controlled perturbations of gold triplet elements based on semantic similarity and syntactic proximity, with details in the Appendix. These candidates cover plausible local and composite deviations from the gold triplets and serve as supervised training instances for verification and editing.

For verifier training, each candidate is compared with the complete gold triplet set to obtain diagnostic annotations under the matching procedure described in the verifier section with Equation~\ref{eq:gold_alignment}. The resulting annotations provide the multi-head supervision
\(
z^\ast = (\mathcal{T}^\ast, \mathcal{A}^\ast, \mathcal{O}^\ast, \mathcal{S}^\ast),
\)
which forms the initial verifier data \(\mathcal{D}_V^0\). For generator training, the extraction data pairs each sentence with its complete gold triplet set. The correction and regeneration instances constitute the editing data \(
\mathcal{D}_{\mathrm{edit}}^0
=
\mathcal{D}_{\mathrm{cor}}^0
\cup
\mathcal{D}_{\mathrm{reg}}^0
\), where the input contains a synthetic erroneous candidate together with an edit condition, and the target is the matched gold triplet.


\subsubsection{Training Objectives}

Let \(\mathcal{H}=\{\mathcal{T},\mathcal{A},\mathcal{O},\mathcal{S}\}\) denote the verifier heads for triplet support and element status prediction. For a verifier mini-batch \(\mathcal{B}_V\), let \(\mathcal{I}_h\) be the subset of examples whose label
for head \(h\) is observed. The verifier objective is
\begin{equation}
\mathcal{L}_V
=
-\sum_{\substack{h\in\mathcal{H}\\|\mathcal{I}_h|>0}}
\frac{\lambda_h}{|\mathcal{I}_h|}
\sum_{i\in\mathcal{I}_h}
\log p_h(z^\ast_{i,h}\mid x_i,c_i),
\label{eq:verifier_loss}
\end{equation}
where \(\lambda_h\) controls the contribution of head \(h\). We use equal
weights for all heads. For candidates without a matched gold triplet, only the triplet-level support head is supervised, and the element-level heads are masked.

The generator is optimized with sequence-to-sequence negative log-likelihood (NLL).
Let \(\mathcal{U}=\{\mathrm{ext},\mathrm{cor},\mathrm{reg}\}\)
denote the extraction, correction, and regeneration roles, and let
\(\mathcal{B}_u\) be the subset of examples assigned to role \(u\) in a
generator mini-batch \(\mathcal{B}_G\). If \(\mathcal{L}_G^{(u)}\) denotes the
negative log-likelihood for role \(u\), the mixed generator objective is
\begin{equation}
\mathcal{L}_G
=
\sum_{\substack{u\in\mathcal{U}\\|\mathcal{B}_u|>0}}
\frac{|\mathcal{B}_u|}{|\mathcal{B}_G|}
\mathcal{L}_G^{(u)}.
\label{eq:generator_loss}
\end{equation}
Thus, each role contributes in proportion to its empirical frequency in the mini-batch, making the grouped objective equivalent to the average NLL over all generator examples.

\subsubsection{Collaborative Training}
\label{sec:collaborative_training}

To reduce mismatches in error patterns, the second stage adapts CoVer to model-generated errors. Starting from \((G_0,V_0)\), each round \(r\) uses the current generator \(G_r\) to decode a candidate pool \(\mathcal{C}_r(x)\) for each training sentence \(x\).
For every generated candidate \(c\in\mathcal{C}_r(x)\), we obtain the gold diagnostic label \(z^\ast\) and the matched gold triplet \(y^\dagger\) using the gold matching procedure in the verifier section with Equation \ref{eq:gold_alignment}.
The verifier data induced by generated candidates are
\(
\mathcal{D}_{V,\mathrm{gen}}^r
=
\{(x,c,z^\ast): c\in\mathcal{C}_r(x)\}.
\)

Generator editing actions are routed based on the current verifier prediction rather than the diagnostic annotation label during verifier training. Specifically,
\(
\hat e_r = R(V_r(x,c)).
\)
If \(\hat e_r\in\{\textsc{Correct},\textsc{Regenerate}\}\), the routed action is converted into an editing prompt \(p_{\hat e_r}\), while the revised target remains the matched gold triplet:
\(
\mathcal{D}_{\mathrm{edit,gen}}^r
=
\{(p_{\hat e_r}(x,c),y^\dagger):
c\in\mathcal{C}_r(x)\}.
\)
Candidates routed to \textsc{Keep} or \textsc{Delete} do not yield generator editing instances. Therefore, both modules remain supervised by gold annotation at the output level. Their interaction is introduced via generator inputs, where each editing instance is based on an edit action derived by the output of the current verifier \(V_r\). 

To stabilize the shift from synthetic to model-generated errors, we replay a decaying subset of the initial synthetic data with a decay ratio
\(
\rho_r=\min(1,\rho_0\gamma^r),
\)
where \(\rho_0\) is the initial replay ratio and \(\gamma\in(0,1)\) controls the decay rate. The round-\(r\) training sets are
\begin{equation}
\begin{aligned}
\widetilde{\mathcal{D}}_V^r
&=
\mathcal{D}_{V,\mathrm{gen}}^r
\cup
\operatorname{Sample}(\mathcal{D}_V^0,\rho_r),\\
\widetilde{\mathcal{D}}_G^r
&=
\mathcal{D}_{\mathrm{ext}}^0
\cup
\mathcal{D}_{\mathrm{edit,gen}}^r
\cup
\operatorname{Sample}(\mathcal{D}_{\mathrm{edit}}^0,\rho_r).
\end{aligned}
\end{equation}
Here, \(\mathcal{D}_{\mathrm{ext}}^0\) is always retained to preserve the
generator's extraction ability. Generated candidates are refreshed at each
round rather than accumulated. The models are then updated on
\(\widetilde{\mathcal{D}}_V^r\) and \(\widetilde{\mathcal{D}}_G^r\) to obtain
\((G_{r+1},V_{r+1})\).

\subsection{Inference}
\label{sec:inference}
At inference time, no gold triplets are available, and all action decisions are made from model predictions. The generator first produces a diverse candidate pool, and duplicates are merged. Each candidate is then iteratively diagnosed by \(V\) and routed by \(R\). \textsc{Keep} adds the candidate to the final set, \textsc{Delete} discards it, \textsc{Correct} and \textsc{Regenerate} call the corresponding generator role and re-verify the revised candidate in the next round. The refinement process terminates when a candidate is kept, deleted, or reaches the maximum verifier step \(N\). Finally, the prediction is obtained by aggregating all kept candidates and removing duplicates.


\section{Experiments}
\label{experiment}

\subsection{Setup}

\paragraph{\textbf{Datasets and Evaluation Metrics.}}
We evaluate our approach on four widely adopted benchmark datasets for ASTE, namely Rest14, Rest15, Rest16, and Laptop14, all of which are derived from the SemEval-2014, SemEval-2015, and SemEval-2016 \citep{Pontiki_semeval_2014, pontiki-etal-2015-semeval, pontiki-etal-2016-semeval}. To ensure the comparability of results with existing work, we follow previous studies \citep{Peng_Xu_Bing_Huang_Lu_Si_2020, xu-etal-2020-position} and employ the same data splits. 
Table~\label{tab:dataset_and_error_statistics} summarizes the dataset statistics. 
Model performance is assessed using precision (P), recall (R), and F1 score. All reported results are averaged over five random seeds.
\begin{table*}[t]
\centering
\begin{tabular}{lcccccc}
\toprule
\multirow{2}{*}{Dataset} 
& \multicolumn{2}{c}{Train} 
& \multicolumn{2}{c}{Dev} 
& \multicolumn{2}{c}{Test} \\
\cmidrule(lr){2-3}
\cmidrule(lr){4-5}
\cmidrule(lr){6-7}
& \#S & \#T & \#S & \#T & \#S & \#T \\
\midrule
Rest14   & 1266 & 2338 & 310 & 577 & 492 & 994 \\
Rest15   & 605  & 1013 & 148 & 249 & 322 & 485 \\
Rest16   & 857  & 1394 & 210 & 339 & 326 & 514 \\
Laptop14 & 906  & 1460 & 219 & 346 & 328 & 543 \\
\bottomrule
\end{tabular}
\caption{Statistics of ASTE datasets. \#S and \#T denote the numbers of sentences and triplets, respectively.}
\end{table*}







\paragraph{\textbf{Baselines.}}
We compare CoVer with representative ASTE baselines covering multiple methodological paradigms.
These include \textbf{sequence tagging} methods: Peng-two-stage \citep{Peng_Xu_Bing_Huang_Lu_Si_2020}, Span-BART \citep{yan-etal-2021-unified}, and TAGS \citep{xianlong-etal-2023-tagging}; \textbf{MRC-based} extraction: Dual-MRC \citep{Dual-MRC21}, COM-MRC \citep{zhai-etal-2022-com}, and Triple-MRC \citep{Zou2024AMS}; \textbf{span-based} extractors: Span-ASTE \citep{xu-etal-2021-learning}, and D2E2S \citep{zhao-etal-2024-dual}; \textbf{table filling} approaches: BDTF \citep{zhang-etal-2022-boundary}, SIMSTAR \citep{SIMSTAR} and MiniConGTS \citep{sun-etal-2024-minicongts}; and \textbf{generative modeling} techniques: GAS \citep{emnlp/ZhangD0YBL21}, Paraphrase \citep{acl/Zhang0DBL20}, LEGO \citep{coling/GaoFLLLLBY22}, MvP \citep{acl/MVP}, and MCL \citep{Wu2025SentimentTE}.

\paragraph{Implementation Details.}
CoVer uses FLAN-T5-base~\citep{flant5} as the generator and DeBERTa-v3~\citep{he2023debertav} at a large size as the verifier, both optimized with AdamW. In initial training, both models are trained for \(5\) epochs with batch size \(16\). The learning rates are \(3\times10^{-5}\) for the generator and \(1\times10^{-5}\) for the verifier. Collaborative training runs for at most \(10\) rounds, with one epoch per model in each round and a replay ratio initialized to \(1.0\) with decay rate \(\gamma=0.5\). During inference, we use beam search with a beam size of \(3\), retain the top-\(2\) candidates, and limit the number of verifier steps to at most \(N=2\). We select models based on validation \(F_1\) and report averages across five random seeds. All experiments are conducted on an NVIDIA H100 GPU.


\begin{table*}[!ht]
  \centering
  \small
  \begin{tabular}{
    p{3.5cm}               
    *{14}{>{\centering\arraybackslash}p{0.55cm}}}
    \toprule
    \cmidrule(lr){2-13}
    \multirow{2}{*}{\textbf{Methods}}
      & \multicolumn{3}{c}{\textbf{Rest14}}
      & \multicolumn{3}{c}{\textbf{Rest15}}
      & \multicolumn{3}{c}{\textbf{Rest16}}
      & \multicolumn{3}{c}{\textbf{Lap14}} & \multirow{2}{*}{\makecell{\textbf{Avg}\\\textbf{F1}}}\\
    \cmidrule(lr){2-4}\cmidrule(lr){5-7}\cmidrule(lr){8-10}\cmidrule(lr){11-13}
      & P & R & F1 & P & R & F1 & P & R & F1 & P & R & F1 & \\
    \midrule
    \multicolumn{14}{l}{\textit{{\scriptsize\textbullet}~\ Sequence tagging}} \\
    Peng-two-stage 
      & 43.24 & 63.66 & 51.46 & 48.07 & 57.51 & 52.32 & 46.96 & 64.24 & 54.21 & 37.38 & 50.38 & 42.87 & 50.22 \\
    Span-BART
      & 65.52 & 64.99 & 65.25 & 59.14 & 59.38 & 59.26 & 66.60 & 68.68 & 67.62 & 61.41 & 56.19 & 58.69 & 62.71 \\
    TAGS
      & 74.92 & 73.81 & 74.36 & 69.55 & 65.25 & \underline{67.33} & 75.40 & 72.48 & 74.17 & 64.69 & 61.89 & 63.26 & 69.78 \\
    \multicolumn{14}{l}{\textit{{\scriptsize\textbullet}~ \ MRC-based}} \\
    Dual-MRC &71.55& 69.14& 70.32& 63.78& 51.87& 57.21& 68.60 &66.24& 67.40 &57.39 &53.88 &55.58& 62.63\\
    COM-MRC 
      & 75.46 & 68.91 & 72.01 & 68.35 & 61.24 & 64.53 & 71.55 & 71.59 & 71.57 & 62.35 & 58.16 & 60.17 & 67.07 \\
    Triple-MRC 
      & / & / & 72.45 & / & / & 62.86 & / & / & 68.65 & / & / & 60.72 & 66.17 \\
    \multicolumn{14}{l}{\textit{{\scriptsize\textbullet}~\ Span-based}} \\
    Span-ASTE 
      & 72.89 & 70.89 & 71.85 & 62.18 & 64.45 & 63.27 & 69.45 & 71.17 & 70.26 & 63.44 & 55.84 & 59.38 & 66.19 \\
    D2E2S 
      & 75.92 & 74.36 & 75.13 & 70.09 & 62.11 & 65.86 & 77.97 & 71.77 & 74.74 & 67.38 & 60.31 & \underline{63.65} & \underline{69.84} \\
    \multicolumn{14}{l}{\textit{{\scriptsize\textbullet}~\ Table filling}} \\
    BDTF & 75.53& 73.24&  74.35 & 68.76&  63.71&  66.12 & 71.44 & 73.13&  72.27&  68.94 & 55.97&  61.74&  68.62\\
    SimSTAR
      & 76.23 & 71.63 & 73.86 & 71.71 & 59.59 & 65.09 & 72.07 & 74.12 & 73.06 & 66.46 & 58.23 & 62.07 & 68.52 \\
    MiniConGTS
      & 76.10 & 75.08 & \underline{75.59} & 66.50 & 63.86 & 65.15 & 75.52 & 74.14 & \underline{74.83} & 66.82 & 60.68 & 63.61 & 69.80 \\
    \multicolumn{14}{l}{\textit{{\scriptsize\textbullet}~\ Generative}} \\
    GPT-3.5-turbo $\dagger$ (zero-shot) &44.88 &55.13& 49.48& 36.02& 53.40& 43.02 &39.92 &57.78 &47.22& 30.04& 41.04& 34.69& 43.60\\
    \quad - Few-shot& 51.51& 65.19 &57.55& 43.34& 63.09& 51.39 &51.12 &71.01 &59.45& 39.79& 50.09& 44.35& 53.19\\
    \quad - CoT &48.47& 59.05& 53.24 &39.51 &56.70& 46.57& 44.03& 63.81 &52.10& 30.48& 40.30 &34.71 &46.66\\
    \quad - CoT + few-shot &49.41 &59.15 &53.85 & 39.02& 56.08 &46.02 &46.49 &66.93 &54.86&33.78 &42.33& 37.57&48.08\\
    GPT-4o$\dagger$ (zero-shot) &32.99 &38.13 &35.37&  27.85& 37.73 &32.05 &32.17 &43.00& 36.80 &17.81 &22.55 &19.90&31.03\\
    \quad - Few-shot &54.11 &66.20& 59.55 & 45.57& 60.41& 51.95& 52.90& 71.01& 60.63 &38.23 &48.61 &42.80&53.73\\
    \quad - CoT &41.21 &53.32 &46.49 &33.07 &50.93 &40.10 &39.14 &58.17 &46.79 &26.98& 37.71 &31.46& 41.21\\
    \quad - CoT + few-shot &46.81& 59.86& 52.54 & 35.08& 53.81 &42.47 &41.53 &61.09 &49.45& 29.71 &40.85& 34.40& 44.72\\
    
    GAS 
      & 65.13 & 72.94 & 68.69 & 57.48 & 62.97 & 60.05 & 65.41 & 68.95 & 67.13 & 59.89 & 56.43 & 58.03 & 63.48 \\
    Paraphrase 
     &  71.11& 	71.40	& 71.25& 61.33	& 65.73& 63.44& 69.99& 	74.24	& 72.05& 62.37	& 57.38	& 59.77& 66.63\\
    LEGO 
      & / & / & 73.70 & / & / & 64.40 & / & / & 69.90 & / & / & 62.20 & 67.55 \\
    MvP 
      & 74.25 & 73.12 & 73.68 & 64.50 & 65.48 & 64.99 & 72.14 & 73.93 & 73.02 & 65.86 & 59.89 & 62.73 & 68.61 \\
    MCL	& 73.87& 	72.72& 	73.29	& 65.55& 	68.80& 	67.14	& 72.71	& 76.37	& 74.79	& 66.47	& 60.96& 	63.59& 	69.70\\
    \textbf{CoVer} (Ours)  &77.17&	74.19	&\textbf{75.64}	&69.20&	67.09	&\textbf{68.11}	&75.26	&76.38&	\textbf{75.81}	&71.93	&60.48&	\textbf{65.66}&	\textbf{71.31}\\
    \bottomrule
  \end{tabular}
  \caption{Main results on four ASTE benchmark datasets. Results marked with \(\dagger\) are obtained from \citep{sun-etal-2024-minicongts}. Bold scores highlight the best result, while underlined F1 scores indicate the second-best results among previously reported baselines.}
  \label{tab:aste-merged}
\end{table*}

\begin{table*}[h]
  \centering
  \small
  \begin{tabular}{
    p{2cm}              
    *{2}{>{\centering\arraybackslash}p{0.6cm}}
    >{\centering\arraybackslash}p{0.66cm}
    *{11}{>{\centering\arraybackslash}p{0.66cm}}}
    \toprule
    \cmidrule(lr){2-14}
    \multirow{2}{*}{\textbf{Methods}}
      & \multicolumn{3}{c}{\textbf{Rest14}}
      & \multicolumn{3}{c}{\textbf{Rest15}}
      & \multicolumn{3}{c}{\textbf{Rest16}}
      & \multicolumn{3}{c}{\textbf{Lap14}} & \multirow{2}{*}{\makecell{\textbf{Avg}\\\textbf{F1}}}\\
    \cmidrule(lr){2-4}\cmidrule(lr){5-7}\cmidrule(lr){8-10}\cmidrule(lr){11-13}
      & P & R & F1 & P & R & F1 & P & R & F1 & P & R & F1 & \\
    \midrule  
    GAS 
      & 65.13 & 72.94 & 68.69 & 57.48 & 62.97 & 60.05 & 65.41 & 68.95 & 67.13 & 59.89 & 56.43 & 58.03 & 63.48 \\
    \; + CoVer & 77.76	 & 70.97 & 	74.20 & 69.71 & 64.62 & 67.02 & 78.23 & 73.27 & 75.60 & 70.40 & 59.41 & 64.38 & 70.30 \\
    \; \textbf{$\Delta$ F1 Gain} &- &-& \textbf{+5.51}& -&- &  \textbf{+6.97}&- & -&  \textbf{+8.47} &- & -& \textbf{+6.35}	& \textbf{+6.82}\\
    Paraphrase 
     &  71.11& 	71.40	& 71.25& 61.33	& 65.73& 63.44& 69.99& 	74.24	& 72.05& 62.37	& 57.38	& 59.77& 66.63\\
     \; + CoVer &  76.58 & 72.88 & 74.66 & 68.61 & 64.70 & 	66.58 & 78.10 & 74.63 & 76.32 & 72.27 & 60.41 & 65.79 & 70.84\\
     \; \textbf{$\Delta$ F1 Gain} &- &-& \textbf{+3.41}  &- & -&  \textbf{+3.14}  & -& -&  \textbf{+4.27} &- & -&   \textbf{+6.02} & \textbf{+4.21}\\
    MvP & 74.25 & 73.12 & 73.68 & 64.50 & 65.48 & 64.99 & 72.14 & 73.93 & 73.02 & 65.86 & 59.89 & 62.73 & 68.61 \\
    \; + CoVer & 77.87&72.96&75.33&72.4&66.35&69.23&77.88&75.72	&76.78&72.21&61.47&66.4&71.94\\
    \; \textbf{$\Delta$ F1 Gain}  &-& -&  \textbf{+1.65}& -& -&  \textbf{+4.24}&- & -&  \textbf{+3.76}&- &- &  \textbf{+3.67} & \textbf{+3.33}\\
    \bottomrule
  \end{tabular}
  \vspace{1mm}
  \caption{Results obtained when augmenting the generative models with the proposed CoVer framework.}
  \label{tab:aste-augment}
\end{table*}


\subsection{Main Results}

\paragraph{\textbf{CoVer achieves the best overall performance.}}
Table~\ref{tab:aste-merged} reports the main results on four ASTE benchmarks.
CoVer achieves the best average F1 score across datasets at $71.31$.
Compared with the strongest previously reported baseline, D2E2S, CoVer improves the average F1 score by about $1.5$ points. The gains are consistent across domains. A closer comparison with prior baselines shows that CoVer provides a favorable balance between precision and recall. On Rest16, CoVer obtains the highest recall among supervised baselines, and on Rest15 it achieves the best F1 with a strong precision--recall balance. On Laptop14, CoVer achieves a substantially higher precision than previous methods, obtaining 71.93 precision while maintaining a competitive recall of 60.48. This suggests that CoVer, with structured editing guided by a collaborative verifier, does not simply increase the number of extracted triplets but improves candidate quality while recovering additional correct triplets.

\paragraph{\textbf{CoVer consistently enhances diverse ASTE backbones.}}

We instantiate CoVer on three generative ASTE backbones that differ in output design and candidate diversity: extraction-style decoding (GAS), paraphrase-style decoding (Paraphrase), and multi-order tagging (MvP).
Table~\ref{tab:aste-augment} shows that CoVer consistently improves all three backbones, indicating that the proposed verify-and-correct procedure is not tied to a specific output format.
For GAS and Paraphrase, CoVer brings large average F1 gains of $+6.82$ and $+4.21$, respectively.
The improvement is especially pronounced on Rest15 and Rest16, where the baseline candidates contain sufficient diversity but also many locally repairable errors.
For MvP, CoVer also improves performance, achieving an average gain of $+3.33$. This suggests that CoVer benefits most when the candidate pool contains diverse hypotheses whose errors are structurally repairable rather than merely redundant alternatives.
Overall, these results support the intended role of CoVer as an effective augmentation framework that can be attached to heterogeneous generative ASTE models.

\subsection{Ablation Study}
\begin{table}[t]
\centering
\small
\setlength{\tabcolsep}{3pt}
\begin{tabular}{
    p{3.7cm}
    *{4}{>{\centering\arraybackslash}p{1.8cm}}
    *{3}{>{\centering\arraybackslash}p{0.65cm}}}
\toprule
\multirow{2}{*}{\textbf{CoVer Setting}} 
& \multicolumn{3}{c}{\textbf{Training}} 
& \multicolumn{1}{c}{\textbf{Inference}} 
& \multicolumn{3}{c}{\textbf{Performance}} \\
\cmidrule(lr){2-4} \cmidrule(lr){5-5} \cmidrule(lr){6-8}
& \textbf{Gen. Edit Supervision} 
& \textbf{Fine-grained Verifier} 
& \textbf{Collaborative Training} 
& \textbf{Structured Edits} 
& \textbf{P} 
& \textbf{R} 
& \textbf{F1} \\
\midrule
Direct SFT& -- & -- & -- & -- & 66.28&65.42&65.79\\
Synthetic-only Training 
& \checkmark & \checkmark & -- & \checkmark 
& 58.87 & \textbf{73.36} & 65.28 \\

CT w/ Binary Verifier 
& -- & -- & \checkmark & -- 
& 71.64 & 69.50 & 70.49 \\

CT w/ Fine-grained Verifier 
& -- & \checkmark & \checkmark & -- 
& 72.24 & 68.91 & 70.48 \\

Filter-only Inference 
& \checkmark & \checkmark & \checkmark & -- 
& \textbf{74.93} & 67.69 & 71.02 \\

Full CoVer 
& \checkmark & \checkmark & \checkmark & \checkmark 
& 73.39 & 69.53 & \textbf{71.31} \\
\bottomrule
\end{tabular}
\vspace{2mm}
\caption{Ablation results averaged over four ASTE datasets. Gen. Edit denotes generator edit supervision; Fine-grained Verifier denotes verifier supervision for diagnosing element-level errors; Collaborative Training (CT) denotes training on model-generated errors; and Structured Edits denotes inference edit actions.}
\label{tab:ablation}
\end{table}

\paragraph{\textbf{Collaborative verification suppresses false positives, and editing improves recall.}}
Table~\ref{tab:ablation} presents an ablation study averaged over four datasets and five random seeds. 
Direct SFT obtains an F1 score of 65.79, while Synthetic-only Training achieves a similar F1 of 65.28 with much higher recall but substantially lower precision. Synthetic-only Training still enables structured edits at inference, but the verifier and editor are trained only on synthetic perturbations rather than model-generated errors.
This indicates that synthetic error supervision can encourage recovery-oriented editing, but it is insufficient for handling realistic errors and tends to introduce false positives.
In contrast, collaborative training (CT) substantially improves candidate quality. CT with a binary verifier improves F1 from 65.28 to 70.49, mainly by increasing precision. 
Using a fine-grained verifier under the same filtering-only inference setting achieves comparable F1, with slightly higher precision but lower recall than the binary verifier. 
This suggests that fine-grained diagnosis alone is not fully exploited when it is used only to accept or reject candidates.

When structured edits are removed at inference, Filter-only Inference achieves the highest precision of 74.93 but reduces recall to 67.69, showing that verifier-guided filtering effectively suppresses false positives but may discard partially correct triplets. 
Full CoVer restores recall to 69.53 and achieves the best F1 of 71.31 by applying structured edit actions to recover valid candidates. 
Overall, the results show that collaborative training improves precision by exposing the model to realistic errors, while structured inference edits recover incomplete predictions that filtering alone would remove.

\subsection{Further Analysis}
\begin{figure*}
\centering
\begin{minipage}[t]{0.47\textwidth}
    \centering
    \includegraphics[width=\linewidth]{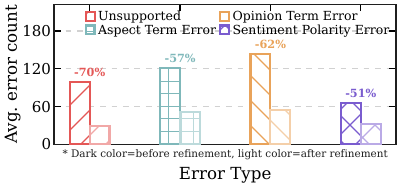}
    \vspace{-1mm}
    \centerline{\small (1) Error breakdown before and after refinement.}
\end{minipage}
\hfill
\begin{minipage}[t]{0.5\textwidth}
    \centering
    \includegraphics[width=\linewidth]{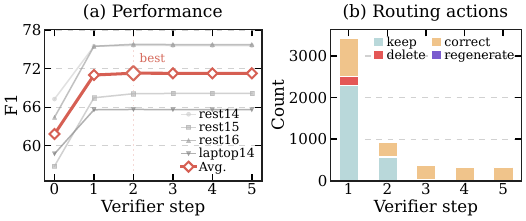}
    \vspace{-2mm}
    \centerline{\small (2) Effect of verifier steps.}
\end{minipage}
\vspace{2mm}
\caption{
Further analysis of refinement behavior. 
(a) CoVer reduces unsupported triplets and fine-grained element errors after refinement. 
(b) F1 rises sharply in the first two verifier steps and then stabilizes, while most routing actions also concentrate on early steps.
}
\label{fig:error-step-analysis}
\end{figure*}
\paragraph{\textbf{CoVer reduces both unsupported and partially incorrect triplets.}}
Figure~\ref{fig:error-step-analysis}(1) presents the averaged error breakdown before and after iterative refinement across four datasets. CoVer reduces unsupported errors by 70\%, indicating that verifier diagnosis effectively removes predictions
that cannot be matched to a gold triplet under the structured matching rule. Beyond unsupported errors, CoVer also substantially reduces fine-grained element errors, including aspect term errors, opinion term errors, and sentiment polarity errors. This suggests that most erroneous candidates are not completely wrong, but contain local mistakes in one component of the triplet. 
By predicting fine-grained candidate status and routing candidates to appropriate edit actions, CoVer can distinguish between candidates that should be kept, removed, or revised according to error severity. Therefore, the iterative refinement process improves triplet quality at the element level rather than merely filtering out invalid predictions.

\paragraph{\textbf{CoVer achieves most refinement gains within two verifier steps.}}
Figure~\ref{fig:error-step-analysis}(2)(a) shows the effect of the verifier step.
The F1 score increases sharply after the first verifier step and reaches its
best or near-best value within the first two steps. After that, the curve
becomes stable, suggesting that additional verifier steps bring limited benefit
and are less cost-effective. The routing action distribution in Figure~\ref{fig:error-step-analysis}(2)(b) exhibits the same trend. Most edit actions are triggered in the early steps, while later steps involve far fewer modifications. This indicates that most errors are identified and handled effectively in early steps, after which the predictions gradually converge to stable outputs.

\begin{figure*}
\centering
\begin{minipage}[t]{0.42\textwidth}
    \centering
    \includegraphics[width=\linewidth]{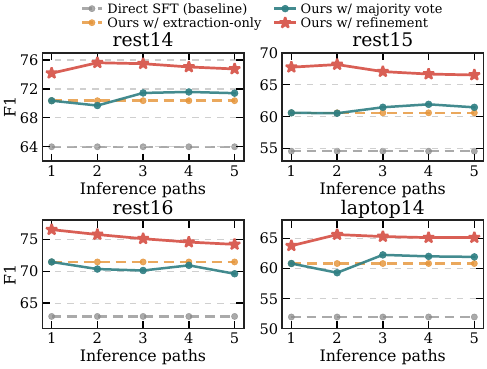}
    \vspace{-1mm}
    \centerline{\small (1) Effect of the number of inference paths \(k\).}
\end{minipage}
\hfill
\begin{minipage}[t]{0.53\textwidth}
    \centering
    \includegraphics[width=\linewidth]{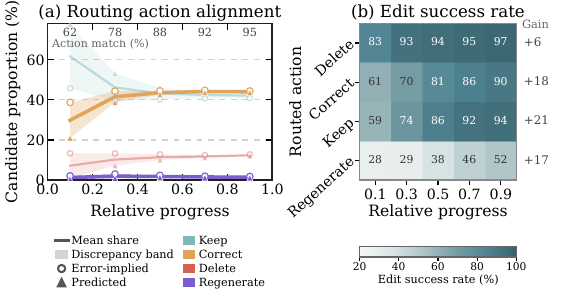}
    \vspace{-1mm}
    \centerline{\small (2) Collaborative training dynamics.}
\end{minipage}
\vspace{2mm}
\caption{
Analysis of inference-path scaling and collaborative training. 
(1) CoVer consistently outperforms extraction-only and majority voting with only a few inference paths. 
(2) Routing action alignment and one-step edit success rate improve during collaborative training.
}
\label{fig:path-training-analysis}
\end{figure*}

\paragraph{\textbf{CoVer outperforms majority voting with only a few inference paths.}}
Figure~\ref{fig:path-training-analysis}(1) compares CoVer with alternative strategies under varying inference paths \(k\). CoVer consistently surpasses extraction-only and majority voting by leveraging collaborative verifier feedback for refinement. 
While performance peaks at \(k{=}2\), increasing \(k\) yields diminishing returns but sustains a high performance plateau despite the influx of noisy candidates. Consequently, CoVer maintains its consistent advantage over the compared candidate-level selection baselines across all configurations.
Crucially, this superior accuracy does not impose prohibitive computational overhead. As shown in Table~\ref{tab:efficiency}, while CoVer incurs slightly higher latency than majority voting due to the verification stage, reducing the \textit{beam width} from \(3\) to \(2\) effectively narrows this gap. This configuration yields a \(14.6\%\) latency reduction (\(1.17\times\) speedup) with only a negligible \(0.10\) \(F_1\) drop. Therefore, setting \(k{=}2\) combined with a moderate beam width can offer a favorable trade-off between effectiveness and efficiency for practical deployment.

\begin{table}[h]
\centering
\small
\begin{tabular}{
  >{\raggedright\arraybackslash}p{2.25cm}  
  >{\centering\arraybackslash}p{1cm}   
  >{\centering\arraybackslash}p{1cm}   
  >{\centering\arraybackslash}p{2cm}   
  >{\centering\arraybackslash}p{2cm}   
  >{\centering\arraybackslash}p{2.35cm}   
}
\toprule
\textbf{Method} &\textbf{Beams} &  \(\mathbf{F_1}\) & \textbf{Latency}(s/sent.) & \textbf{Relative Cost} & \(N_G/N_V\) \\
\midrule
Majority Vote & 2 & 63.20 & 0.57 & 1.00 & 1.00 / 0.00 \\
CoVer         & 2 & \textbf{71.20} & 0.82 & 1.44 & 2.16 / 3.25 \\
\midrule
Majority Vote &3 & 64.79 & 0.71 & 1.00 & 1.00 / 0.00 \\
CoVer         &3 &  \textbf{71.30} & 0.96 & 1.35 & 2.15 / 3.24 \\
\bottomrule
\end{tabular}
\vspace{2mm}
\caption{
Performance and efficiency trade-off of majority voting vs.\ CoVer. s/sent. refers to seconds per sentence, while \(N_G/N_V\) denote average generator and verifier calls.
}
\label{tab:efficiency}
\end{table}

\paragraph{\textbf{Collaborative training aligns routing with error-implied actions.}}
We further analyze whether the proposed routing action is well matched to the errors that actually arise during collaborative training.
For each candidate, we first derive an error-implied action by applying the deterministic error-to-action rule to its observed error type.
This action serves as a diagnostic reference indicating which routing decision is appropriate for the candidate's observed failure mode.
Figure~\ref{fig:path-training-analysis}(2)(a) compares the distribution of these error-implied actions with the predicted actions over training.

The early-stage behavior reveals the main learning challenge.
At the beginning of training, the \textsc{Keep} action is over-predicted, and refinement actions are under-predicted, especially for the \textsc{Correct} action.
This indicates that the model before collaborative training tends to preserve candidates even when observed candidate errors suggest a local edit is needed, revealing a mismatch between its routing behavior and error pattern.
As collaborative training proceeds, this discrepancy rapidly decreases.
The predicted action distribution becomes increasingly close to the error-implied distribution, and the routing action match improves from $62\%$ to $95\%$.
By the final progress bin, the predicted and error-implied compositions nearly coincide.
This trend shows that the router is not simply learning a fixed action prior. Instead, it learns to assign actions that are consistent with the actual error modes observed in the candidate pool.

The limiting action composition also validates the design of the routing space.
Most candidates are routed to \textsc{Correct}, reflecting that many residual ASTE errors are localized, preserving the correct triplet structure but constraining a single incorrect element.
\textsc{Keep} and \textsc{Delete} are the next most frequent categories, corresponding to already correct candidates and unsupported predictions with multiple errors, respectively.
In contrast, \textsc{Regenerate} remains rare, indicating that full regeneration is only needed for compound or severely mismatched candidates.
Thus, the four routing actions are not arbitrary choices. Their learned usage reflects the empirical structure of observed candidate errors.

\paragraph{\textbf{Routed edits become more successful as collaboration proceeds.}}
Figure~\ref{fig:path-training-analysis}(2)(b) further examines whether these routed actions lead to successful refinement.
We report the one-step edit success rate for each routed action across training.
All actions become more reliable as collaboration proceeds.
\textsc{Delete} starts from a relatively high success rate and further improves from $83\%$ to $97\%$, indicating that unsupported candidates are comparatively easy to identify and remove.
\textsc{Correct} improves from $61\%$ to $90\%$, showing that local edits increasingly resolve the diagnosed error rather than introducing new mismatches.
\textsc{Keep} improves from $59\%$ to $94\%$, suggesting that the router becomes more conservative in preserving candidates and learns to keep them only when they are genuinely correct.
Although \textsc{Regenerate} remains the hardest action, its success rate still rises from $28\%$ to $52\%$, reflecting better handling of compound errors over training.
Together with (a), these trends show that collaborative training does not merely shift the action mix. Instead, it makes the predicted action match the error-implied target, and those actions increasingly achieve their intended local outcome.

\section{Conclusion}
\label{sec:conclusion}

We introduced CoVer, a collaborative verification framework for ASTE
refinement. 
CoVer addresses the granularity mismatch between candidate-level selection and element-level recoverable errors by diagnosing triplet support and element statuses, then converting these diagnostics into structured edit actions.
To make this interaction trainable, CoVer aligns verifier supervision and generator edit targets through controlled synthetic errors and further adapts both modules to model-generated errors.
Experiments show that CoVer improves extraction completeness while maintaining precision by reducing both unsupported and localized element errors. 

\bibliographystyle{unsrt}
\bibliography{references}

\end{document}